\documentclass[sigconf,balance=false]{acmart}
\AtBeginDocument{%
  }
\usepackage{booktabs}
\usepackage{graphicx}
\usepackage{stfloats}

\newcommand{\duplextablestyle}[1]{%
  \small
  \setlength{\tabcolsep}{#1}%
  \renewcommand{\arraystretch}{1.12}%
}

\setcopyright{none}
\renewcommand\footnotetextcopyrightpermission[1]{}
\acmConference[KDD '27]{ACM SIGKDD Conference on Knowledge Discovery and Data Mining}
  {August 1--5, 2027}{San Jose, CA, USA}

\begin{document}

\title{DuplexFlow: Projection-Guided Dual-Frame Flow Matching for RNA 3D Structure Generation}

\author{Yujing Bian}
\email{ybian3@ncsu.edu}

\affiliation{%
  \department{Department of Electrical and Computer Engineering}
  \institution{North Carolina State University}
  \city{Raleigh}
  \state{North Carolina}
  \country{USA}
}

\author{Kaixiong Zhou}
\email{kzhou22@ncsu.edu}

\affiliation{%
  \department{Department of Electrical and Computer Engineering}
  \institution{North Carolina State University}
  \city{Raleigh}
  \state{North Carolina}
  \country{USA}
}



\begin{abstract}
RNA 3D structure generation requires jointly modeling global backbone
organization and local backbone--nucleobase geometry. Existing frame-based
generators commonly represent each nucleotide with a single backbone frame,
leaving nucleobase placement to template-based downstream reconstruction. We
introduce \textsc{DuplexFlow}, a sequence-free flow-matching model that
represents each nucleotide with an absolute backbone frame and a nucleobase
frame defined relative to it, thereby explicitly generating nucleobase
translation and orientation. Its dual-stream $\mathrm{SE}(3)$-equivariant
denoiser maintains specialized backbone and nucleobase states and exchanges
information through local geometric message passing.

DuplexFlow also incorporates local physical guidance without an auxiliary
projection loss. During denoising, a fixed geometric operator corrects selected
bond lengths and angles at adjacent nucleotide linkages. The induced coordinate
changes are encoded as features and supplied to subsequent geometric
message passing, allowing the network to refine its prediction using structured
local feedback rather than treating projection as final postprocessing.

We evaluate unconditional generation for RNAs of 40--150 nucleotides. Under a
matched backbone-level protocol, the default DuplexFlow model increases scTM
validity from 0.358 to 0.454, a 26.8\% relative improvement, and reduces mean
MolProbity clashscore from 29.28 to 17.49, a 40.3\% reduction, relative to
RNA-FrameFlow. An expanded-neighborhood variant further increases scTM validity
to 0.533, but with lower diversity and novelty, indicating a trade-off between
designability and structural coverage. For full-atom evaluation, RNA-FrameFlow
uses backbone-conditioned template reconstruction, whereas DuplexFlow
instantiates nucleobases using their generated positions and orientations.
Under these respective reconstruction pipelines, DuplexFlow reduces mean
full-atom clashscore from 169.52 to 106.99 (36.9\%) and gRNAde perplexity from
1.627 to 1.551 (4.7\%). These trends remain stable across 50--100 integration
steps, and ablations show that projection feedback improves designability and
steric quality beyond postprocessing alone.
\end{abstract}

\keywords{RNA structure generation, flow matching, geometric deep learning,
SE(3)-equivariant networks}
\maketitle

\section{Introduction}
\label{sec:introduction}

RNA molecules adopt intricate three-dimensional conformations that enable catalysis, molecular recognition, regulation, and assembly~\cite{vicens2022rnaStructure,ganser2019rnaDynamics}. Generating realistic RNA structures is therefore important for exploring RNA structural space and designing molecules with desired functions, including engineered nanostructures and therapeutic molecules~\cite{han2017rnaOrigami,yesselman2019rnaDesign,damase2021rnaTherapeutics}. Despite recent progress in biomolecular generative modeling, RNA structure generation remains particularly challenging. Its global fold is formed by a flexible sugar--phosphate backbone, whereas local organization and tertiary packing strongly depend on the positions and orientations of nucleobases. These two geometric levels are inseparable: a plausible backbone does not necessarily imply plausible nucleobase stacking, nucleobase pairing, glycosidic geometry, or backbone--nucleobase steric compatibility, and the two must be modeled jointly.

Most frame-based RNA generative models represent each nucleotide using a single rigid frame associated with its backbone~\cite{anand2025rnaframeflow}. Although this representation naturally supports $\mathrm{SE}(3)$-equivariant geometric modeling, it leaves nucleobase geometry implicit. Nucleobase atoms must either be reconstructed from a fixed template or introduced through a downstream procedure that does not participate in generation. Consequently, a model may produce structures that appear reasonable according to backbone-level metrics while containing poorly oriented nucleobases, incompatible local geometry, or severe clashes after full-atom reconstruction. This creates a mismatch between the geometry represented by the generative model and the geometry that ultimately determines whether its output corresponds to a physically plausible RNA structure.

Moving beyond backbone-only generation requires addressing two related problems. First, the generative representation must explicitly capture both the global backbone organization and the local placement of nucleobases. Directly predicting two independent absolute frames, however, introduces redundant global degrees of freedom and obscures the local relationship between the backbone and its attached nucleobase. Second, local phosphodiester-linkage violations should be able to influence the generative prediction itself. Existing approaches commonly introduce additional geometry or clash losses, whose relative weights require careful tuning, or apply relaxation and projection only after sampling. Auxiliary losses provide indirect supervision, whereas post-generation correction can modify the final structure but does not inform the model where its intermediate prediction violates local RNA geometry.

We present \textsc{DuplexFlow}, a sequence-free flow-matching framework for joint RNA backbone and nucleobase geometry generation. DuplexFlow represents each nucleotide using two coupled rigid frames: an absolute backbone frame and a nucleobase frame parameterized relative to the backbone. The backbone frame describes the global sugar--phosphate scaffold, while the relative nucleobase frame captures local base attachment and orientation. The corresponding absolute nucleobase position and orientation are recovered by composing the backbone and relative nucleobase frames. This parameterization separates global backbone placement from local backbone--nucleobase geometry and allows both components to be modeled explicitly throughout generation.

\begin{figure*}[t]
    \centering
    \includegraphics[width=\textwidth]{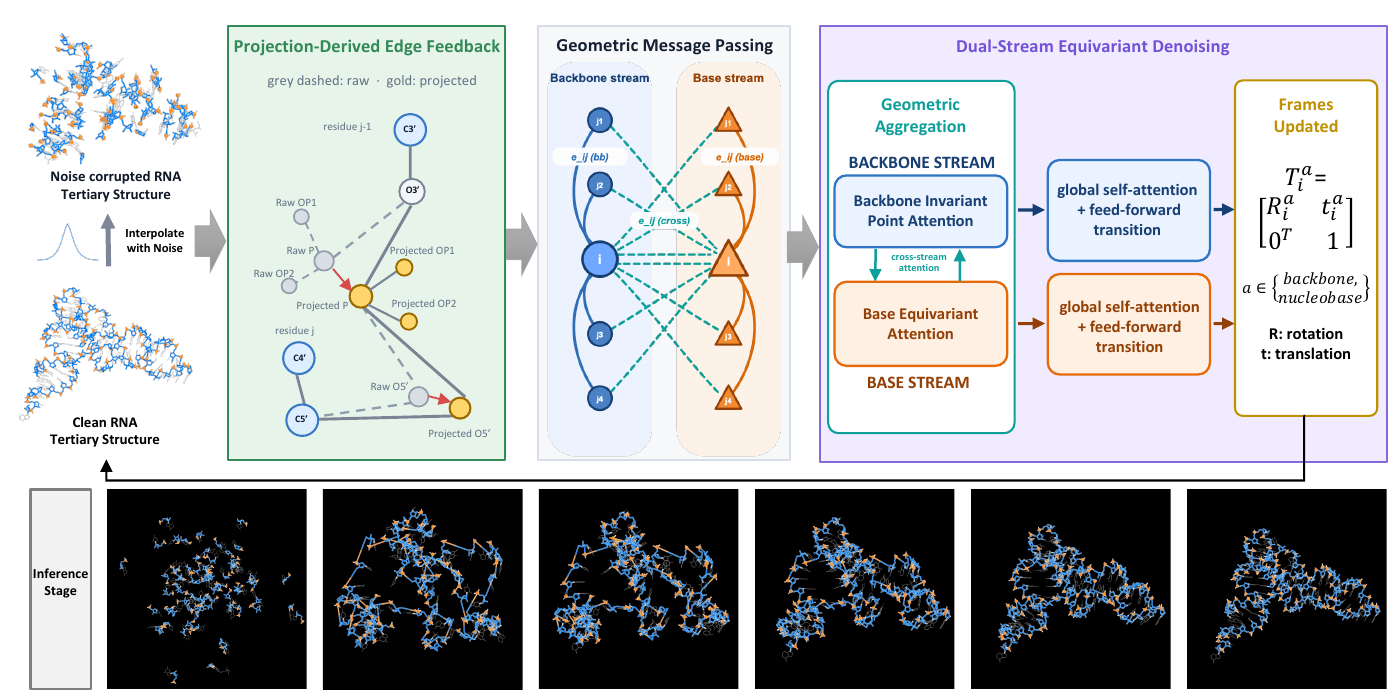}
    \caption{
    \textbf{Overview of DuplexFlow.}
    DuplexFlow evolves coupled backbone and nucleobase frames from noise.
    Local projection corrections augment edge features for dual-stream
    geometric message passing, and iterative frame updates produce the RNA
    structure.
    }
    \Description{
    Pipeline diagram of DuplexFlow showing projection-informed edge features,
    dual-stream geometric message passing, frame updates, and RNA generation.
    }
    \label{fig:duplexflow_overview}
\end{figure*}

DuplexFlow evolves the coupled frames from noise using a dual-stream
$\mathrm{SE}(3)$-equivariant denoiser that maintains specialized backbone and
nucleobase representations while exchanging local geometric information between
them. To incorporate physical information without an additional steric
loss, the model uses projection feedback: it decodes a provisional prediction,
applies a fixed correction toward locally consistent phosphodiester geometry,
and incorporates the resulting coordinate changes into edge representations
used for geometric message passing. The final backbone frames, relative
nucleobase frames, and nucleotide torsions are decoded into explicit RNA
atomic coordinates. DuplexFlow remains sequence-free during generation;
nucleotide identities are introduced only for downstream sequence design and
sequence-specific atomic reconstruction. An overview of \textsc{DuplexFlow} architecture and generation pipeline is shown
in Figure~\ref{fig:duplexflow_overview}.

Our main contributions are as follows:
\begin{itemize}
    \item We introduce a coupled dual-frame representation for RNA structure generation that explicitly models the global backbone scaffold together with the relative position and orientation of each nucleobase, bridging backbone-level generation and nucleobase-aware atomic reconstruction.

    \item We develop a dual-stream $\mathrm{SE}(3)$-equivariant flow denoiser that maintains specialized backbone and nucleobase representations while allowing geometric information to propagate between them throughout generation.

    \item We propose a geometric projection-feedback mechanism that converts
    coordinate changes from a fixed local linkage correction into edge
    features, allowing physical information to guide message passing without
    introducing an additional projection loss.

    \item We evaluate DuplexFlow through backbone-level generation, local
    geometric validity, and sequence-specific atomic reconstruction, together
    with controlled analyses of the separate latent representations, geometric
    neighborhood size, and projection feedback.
\end{itemize}

\section{Related Work}
\label{sec:related_work}

\noindent\textbf{\textit{RNA structure generation.}}
RNA modeling has progressed from fragment assembly and physics-inspired
sampling to learning-based structure prediction and
generation~\cite{das2007rnaPrediction,boniecki2016simrna,watkins2020farfar2,townshend2021ares,li2023drfold,shen2024rhofoldplus}.
Recent generative methods use autoregressive, diffusion, or flow-based
formulations~\cite{morehead2024mmdiff,joshi2025grnade,anand2025rnaframeflow,tarafder2026rnabpflow,li2026duetrna}.
RNA-FrameFlow generates one backbone frame per nucleotide and reconstructs
nucleobases downstream~\cite{anand2025rnaframeflow}, whereas DuetRNA jointly
models sequence and coupled sugar and nucleobase frames~\cite{li2026duetrna}.

\noindent\textbf{\textit{Geometric generative modeling.}}
Diffusion and flow matching support biomolecular generation over coordinates
and rigid transformations~\cite{lipman2023flowmatching,chen2024flowgeneral,yim2023framediff,watson2023rfdiffusion}.
Equivariant neural networks preserve consistency under global rigid
transformations through geometric message passing and
attention~\cite{fuchs2020se3transformer,satorras2021egnn,jing2021gvp,jumper2021alphafold}.
Rigid frames provide a compact representation of molecular position and
orientation, while local geometric neighborhoods focus message passing on
spatially relevant interactions~\cite{wang2019dgcnn,yim2023framediff}.

\noindent\textbf{\textit{Physical guidance and validation.}}
Molecular generators commonly incorporate physical information through
constrained parameterizations, auxiliary objectives, guidance, or
post-generation relaxation~\cite{xu2022geodiff,hoogeboom2022edm,corso2023diffdock}.
For RNA, backbone-level similarity alone does not characterize nucleobase
placement, local linkage geometry, or atomic steric compatibility. These
properties can be examined using established RNA conformational criteria and
MolProbity validation after atomic
reconstruction~\cite{richardson2008rnaBackbone,chen2010molprobity,williams2018molprobity}.
Further discussion is provided in Appendix~\ref{app:additional_related_work}.


\section{Preliminaries}
\label{sec:flow_matching}


\noindent\textbf{\textit{Backbone and nucleobase representation of RNA tertiary structure.}}
An RNA structure comprises an ordered chain of $N$ nucleotides, where $N$
denotes the chain length. We represent the structure as a geometric graph
$G=(V,E)$, where $V$ is the node set and $E$ is the edge set. Each nucleotide
contributes one backbone node and one nucleobase node. Three edge types connect
these nodes: backbone edges encode chain connectivity and local backbone
geometry, nucleobase edges encode relative proximity and orientation, and
cross-type edges encode backbone-to-nucleobase attachment and geometric
compatibility. This representation preserves the distinct roles of backbone
and nucleobase geometry while allowing information to pass between them.

To assign three-dimensional geometry to these nodes, we associate each node
with a rigid coordinate frame. For nucleotide $i$, let
$T_i^{\mathrm{bone}}\in\mathrm{SE}(3)$ denote its absolute backbone frame and
let $\overline{T}_i^{\mathrm{base}}\in\mathrm{SE}(3)$ denote its absolute
nucleobase frame. Here, $\mathrm{SE}(3)$ is the three-dimensional special
Euclidean group, which represents a rigid transformation composed of a
rotation and a translation. We parameterize the nucleobase pose in the
coordinate system of its backbone:
\begin{equation}
    T_i^{\mathrm{base}}
    =\left(T_i^{\mathrm{bone}}\right)^{-1}
      \overline{T}_i^{\mathrm{base}}.
    \label{eq:dual_frame}
\end{equation}
Here, $T_i^{\mathrm{base}}\in\mathrm{SE}(3)$ denotes the
backbone-relative nucleobase frame. Its absolute pose is recovered as
$\overline{T}_i^{\mathrm{base}}
=T_i^{\mathrm{bone}}T_i^{\mathrm{base}}$. For either frame type
$a\in\{\mathrm{bone},\mathrm{base}\}$, the corresponding rigid
transformation has the homogeneous form
\[
T_i^a=
\begin{bmatrix}
R_i^a & t_i^a\\
\mathbf{0}^{\mathsf T} & 1
\end{bmatrix}
\in\mathbb{R}^{4\times4},
\]
where $R_i^a\in\mathrm{SO}(3)$ is the rotation of frame type $a$,
$t_i^a\in\mathbb{R}^3$ is its translation,
$\mathbf{0}\in\mathbb{R}^3$ is the zero vector, and $\mathrm{SO}(3)$ denotes
the three-dimensional special orthogonal group. Separating the absolute
backbone pose from the relative nucleobase pose allows the model to organize
the global RNA scaffold while explicitly retaining local nucleobase
attachment and orientation. Thus, one RNA conformation is represented as
$x=((T_i^{\mathrm{bone}},T_i^{\mathrm{base}}))_{i=1}^{N}$.


\noindent\textbf{\textit{Problem definition.}}
Consider a training dataset of clean RNA structures. For a clean frame state
$x_1$, let $x_t$ denote its corrupted state at flow time $t\in[0,1]$. We
train a model $f_\theta$, where $\theta$ denotes its parameters, to predict
the clean structure:
\begin{equation}
    \widehat{x}_1=f_\theta(x_t,t),
    \label{eq:endpoint_prediction}
\end{equation}
where $\widehat{x}_1$ is the predicted clean frame state. The model also
predicts the nucleotide torsions required for atomic reconstruction.

\noindent\textbf{\textit{Flow matching.}}
Flow matching uses different procedures for learning and generation: training
samples intermediate states directly, while sampling integrates the learned
flow from noise to structured data~\cite{lipman2023flowmatching,anand2025rnaframeflow}.

\noindent\textit{\underline{i) Training process:}}
For each clean state $x_1$, we sample a flow time $t$ and construct $x_t$ by
interpolating between a random frame state $x_0$ and $x_1$. In $x_0$,
translations follow a centered Gaussian distribution and rotations follow an
isotropic distribution on $\mathrm{SO}(3)$. Translation paths are defined in
Euclidean space, while rotation paths follow geodesics on $\mathrm{SO}(3)$.
Given $x_t$ and $t$, the model predicts the clean state according to
Eq.~\eqref{eq:endpoint_prediction}. Training supervises the predicted
backbone and nucleobase frames, with additional supervision on reconstructed
geometry and torsions. Objective details are provided in
Appendix~\ref{app:implementation}.

\noindent\textit{\underline{ii) Sampling process:}}
Generation starts from a random frame state $x_0$ for a requested RNA length.
The learned flow is then integrated from $t=0$ to $t=1$. At each numerical
step, $f_\theta$ predicts the clean structure from the current state $x_t$,
and the frame translations and rotations are advanced toward this prediction
using Euclidean and geodesic updates, respectively. Repeating these updates
transforms the initial random frames into the final RNA geometry.

\section{Method}
RNA-FrameFlow represents each nucleotide by a backbone frame and instantiates
nucleobases during downstream reconstruction, leaving nucleobase placement
outside the generative state~\cite{anand2025rnaframeflow}.
\textsc{DuplexFlow} addresses this limitation by jointly generating backbone
and nucleobase frames within a sequence-free flow-matching framework. The
method combines geometric projection feedback with a dual-stream equivariant
graph neural network. Projection feedback decodes the model's current prediction
into local linkage atoms, estimates the corresponding geometric corrections,
and encodes them as pairwise feedback.
The graph network then uses the augmented edge representations to exchange
messages within and between backbone and nucleobase representations.
\subsection{Geometric Projection Feedback}
\label{sec:feedback}

Frame predictions describe the pose of each nucleotide, but do not explicitly
indicate whether two consecutive nucleotides form a plausible chemical
linkage. At a flow timestep $t$, we expose this missing information by asking
a simple geometric question: how would the model's current prediction need to
move in order to better satisfy local phosphodiester geometry?

\noindent\textbf{\textit{Local linkage projection.}}
During an evaluation of $f_\theta$ at timestep $t$, the network first forms a
provisional structure estimate from the current state $x_t$. Its
predicted backbone frames and torsions are decoded into the linkage-atom
coordinates used by the projector. We denote these coordinates before
projection by $A^{\mathrm{pred}}$. For each consecutive pair of nucleotides
$(i-1,i)$, a fixed geometric operator $\Pi$ adjusts the local linkage in three
stages. It first regularizes the placement of
$\mathrm{O5}'_i$ relative to the sugar of nucleotide $i$, then places
$\mathrm{P}_i$ using both $\mathrm{O3}'_{i-1}$ and $\mathrm{O5}'_i$, and
finally moves $\mathrm{OP1}_i$ and $\mathrm{OP2}_i$ consistently with the
updated phosphate geometry. These adjustments preserve the predicted local
orientation where possible while moving the selected bond lengths and angles
toward reference RNA geometry~\cite{gelbin1996nucleicGeometry,
richardson2008rnaBackbone}. We denote the projected coordinates by
$A^{\mathrm{proj}}$ and the required coordinate correction by $\Delta A$:
\begin{equation}
    A^{\mathrm{proj}}=\Pi(A^{\mathrm{pred}}),
    \qquad
    \Delta A=A^{\mathrm{proj}}-A^{\mathrm{pred}}.
    \label{eq:projection}
\end{equation}
Thus, each vector in $\Delta A$ specifies how one reconstructed atom would
move under the local geometric correction.

\noindent\textbf{\textit{Feedback to edge representations.}}
The feedback is injected into the edge representations used by the denoiser,
which are defined in detail in the next subsection.
We convert $\Delta A$ into an explicit feature for each directed edge between
consecutive nucleotides. For pair type $k$, let $z_{ij}^{k}$ denote the
embedding of an edge with receiver $i$ and source $j$, where
$k\in\{\mathrm{backbone},\mathrm{base},\mathrm{cross}\}$. Consider the
linkage between nucleotides $i-1$ and $i$. Let
$\mathcal Q=\{\mathrm{O5}',\mathrm{P},\mathrm{OP1},\mathrm{OP2}\}$ denote
the four corrected atoms of nucleotide $i$, and let $\Delta a_i^q\in
\mathbb{R}^3$ be the displacement of atom $q\in\mathcal Q$. For the edge
$z_{i-1,i}^{k}$, where nucleotide $i$ sends information to nucleotide $i-1$,
each displacement is expressed in the local backbone frame of source
nucleotide $i$:
\begin{equation}
\begin{aligned}
u_{i-1,i}
    &=\left[
      \left(R_i^{\mathrm{bone}}\right)^{\mathsf T}\Delta a_i^q
      \right]_{q\in\mathcal Q},\\
u_{i,i-1}
    &=\left[
      \left(R_{i-1}^{\mathrm{bone}}\right)^{\mathsf T}\Delta a_i^q
      \right]_{q\in\mathcal Q}.
\end{aligned}
\label{eq:local_projection_displacements}
\end{equation}
Here, $R_i^{\mathrm{bone}}$ is the rotation of the backbone frame defined in
Eq.~\eqref{eq:dual_frame}, and $u_{i-1,i}$ contains the four local
three-dimensional displacements. For the reverse edge $z_{i,i-1}^{k}$, the same
correction is expressed in the local backbone frame of source nucleotide
$i-1$. This construction gives the two message directions distinct geometric
descriptions.

The complete edge feedback $r_{ij}\in\mathbb{R}^{22}$ concatenates four
types of information:
\begin{equation}
    r_{ij}
    =
    \left[
    u_{ij},\,
    \bigl(\|\Delta a_i^q\|_2\bigr)_{q\in\mathcal Q},\,
    \Delta d_i,\,
    s_{ij}
    \right].
    \label{eq:projection_pair_feature}
\end{equation}
The first term contains the four local displacement vectors, giving 12
values. The second contains their four magnitudes. The vector
$\Delta d_i\in\mathbb{R}^{5}$ records how projection changes the
$\mathrm{C5}'$--$\mathrm{O5}'$, $\mathrm{O3}'$--$\mathrm{P}$,
$\mathrm{P}$--$\mathrm{O5}'$, $\mathrm{P}$--$\mathrm{OP1}$, and
$\mathrm{P}$--$\mathrm{OP2}$ bond lengths. Finally,
$s_{i-1,i}=1$ and $s_{i,i-1}=-1$ distinguish the two edge directions.

Finally, three separate MLPs map $r_{ij}$ to the backbone, nucleobase, and
cross-stream edge-embedding spaces. Each mapped feature is scaled according
to the flow time and added to its original edge embedding. Only edges between
consecutive nucleotides are modified, and the resulting embeddings are used
for graph message passing. Further details are provided in Appendix~\ref{app:projection_details}.

\subsection{Dual-Stream Equivariant Denoiser}
\label{sec:denoiser}

With this feedback available on the edge representations, $f_\theta$ jointly
refines backbone and nucleobase geometry through two interacting graph
streams. We next describe how these streams represent the RNA, exchange local
geometric information, and update the generated frames.

\noindent\textbf{\textit{Node and edge representations.}}
At timestep $t$, the model assigns each nucleotide a backbone state and a
nucleobase state, collected as
$S^{\mathrm{bone}},S^{\mathrm{base}}\in\mathbb{R}^{N\times D_s}$.
The two states use the same residue-index and flow-time information but are
embedded separately so that they can specialize in the two geometries. For
each edge type $k$, the edge embeddings form
$Z^k=(z_{ij}^k)_{i,j=1}^{N}\in\mathbb{R}^{N\times N\times D_z}$.
Each embedding combines the states of its receiver and source, their sequence
separation, and geometry that is invariant to a global rigid transformation.
Backbone edges emphasize backbone proximity, nucleobase edges describe
relative nucleobase position and plane orientation, and cross-stream edges
encode backbone--nucleobase geometry. This construction follows the general
principle of encoding molecular interactions with rigid-motion-consistent
geometric features~\cite{fuchs2020se3transformer,satorras2021egnn}. The
projection feedback is added before message aggregation. Complete edge
features are provided in
Appendix~\ref{app:pair_features}.

\noindent\textbf{\textit{KNN-based geometric message passing.}}
At flow timestep $t$, the two streams exchange geometric information using
the current node states, edge embeddings, and frame geometry. For nucleotide
$i$, the backbone and nucleobase messages are
\begingroup
\small
\begin{equation}
\begin{aligned}
m_i^{\mathrm{bone}}
&=\sum_{j\in\mathcal N_i^{\mathrm{bone}}}
  M_{ij}^{\mathrm{bone}\leftarrow\mathrm{bone}}
 +\sum_{j\in\mathcal N_i^{\mathrm{base}\rightarrow\mathrm{bone}}}
  M_{ij}^{\mathrm{bone}\leftarrow\mathrm{base}},\\[-1pt]
m_i^{\mathrm{base}}
&=\sum_{j\in\mathcal N_i^{\mathrm{base}}}
  M_{ij}^{\mathrm{base}\leftarrow\mathrm{base}}
 +\sum_{j\in\mathcal N_i^{\mathrm{bone}\rightarrow\mathrm{base}}}
  M_{ij}^{\mathrm{base}\leftarrow\mathrm{bone}}.
\end{aligned}
\label{eq:dual_stream_messages}
\end{equation}
\endgroup
Here, $M_{ij}^{a\leftarrow b}$ is the learned contribution from source $j$ in
stream $b$ to receiver $i$ in stream $a$. The first term in each equation
aggregates neighbors from the same stream, while the second carries
information from the other stream.

Each neighborhood is constructed at timestep $t$ from the current frame
origins and contains the $K$ spatially nearest source frames of the specified
type. Sequence-local residues satisfying $|i-j|\leq4$ are also retained. This
construction follows geometric graph networks that restrict message passing
to local neighborhoods~\cite{wang2019dgcnn}. In our setting, it focuses each
update on nearby frames rather than aggregating every distant pair.

\noindent\textbf{\textit{State update and output.}}
The model alternates message passing within and between the backbone and
nucleobase streams to update their node and edge representations. The
resulting representations update $T^{\mathrm{bone}}$ and
$T^{\mathrm{base}}$, allowing the two geometric components to be refined
jointly. The final output of $f_\theta$ is the predicted clean structure
$\widehat{x}_1=((\widehat T_i^{\mathrm{bone}},
\widehat T_i^{\mathrm{base}}))_{i=1}^{N}$ together with nucleotide torsions.

\noindent\textbf{\textit{Training procedure.}}
For each clean training structure $x_1$, we independently sample a flow time
$t\in[t_{\min},1-t_{\min}]$ and random initial frames $x_0$, where
$t_{\min}>0$ excludes the numerical endpoints of the trajectory.
Interpolating their translations and rotations with those of $x_1$ produces
the noisy state $x_t$. Given $(x_t,t)$, the model constructs the projection
feedback described above, incorporates it into the adjacent edge embeddings,
and predicts $\widehat{x}_1$ together with nucleotide torsions. Training compares the
predicted and clean backbone and nucleobase frames, with additional
supervision on reconstructed geometry and torsions. A new $t$ is sampled each
time a structure is used, allowing the model to learn across the flow
trajectory without unrolling all sampling steps during training. Complete
objective definitions are given in Appendix~\ref{app:implementation}.

\subsection{Sampling and Atomic Reconstruction}
\label{sec:reconstruction}

Starting from random frames, generation repeatedly evaluates $f_\theta$ along
the learned flow and decodes the resulting geometry into atomic coordinates.

\noindent\textbf{\textit{Flow-based sampling.}}
For a requested RNA with length $N$, we initialize the backbone and nucleobase
translations from centered Gaussian noise and their rotations from an
isotropic distribution on $\mathrm{SO}(3)$. Let
$t_0<t_1<\cdots<t_L=1$ be the integration times. At timestep $t_n$,
$f_\theta$ takes the current state $x_{t_n}$, constructs the projection
feedback described in Section~\ref{sec:feedback}, and predicts the clean
structure
$\widehat{x}_1=f_\theta(x_{t_n},t_n)$. Using the frame notation introduced in
Section~\ref{sec:flow_matching}, for
$a\in\{\mathrm{bone},\mathrm{base}\}$, let $t_i^{a}(t_n)$ be the translation
of nucleotide $i$ at the current flow time and let $\hat{t}_i^{a}(1)$ be its
predicted clean translation. The linear-path Euler update is
\begingroup
\small
\begin{equation}
    t_i^{a}(t_{n+1})
    =
    t_i^{a}(t_n)
    +\frac{t_{n+1}-t_n}{1-t_n}
    \left(\hat{t}_i^{a}(1)-t_i^{a}(t_n)\right).
    \label{eq:sampling_euler}
\end{equation}
\endgroup
Backbone and nucleobase translations follow the same update with their
corresponding time schedules. The rotations $R_i^{a}(t_n)$ are updated toward
their predicted clean values $\widehat R_i^{a}(1)$ along geodesics on
$\mathrm{SO}(3)$, using the rotational sampling
schedule~\cite{chen2024flowgeneral,anand2025rnaframeflow}. Repeating these
translation and rotation updates yields the final backbone frames,
nucleobase poses, and nucleotide torsions.

\noindent\textbf{\textit{Atomic reconstruction.}}
The predicted frames and torsions are decoded into a sugar--phosphate
backbone, and the predicted nucleobase poses place nucleotide-specific
templates to obtain an atomic structure. Since generation is sequence-free,
we use gRNAde~\cite{joshi2025grnade} to design a sequence for each generated
structure. The resulting A, C, G, and U identities select the corresponding
atomic templates, which are placed using the predicted nucleobase poses.

\section{Experiments}
\label{sec:experiments}

We evaluate \textsc{DuplexFlow} with the following questions: (i) can coupled
backbone and base generation preserve the backbone-level quality of a
single-frame flow model; (ii) does explicit base-frame modeling improve
physical validity and enable meaningful full-atom evaluation; (iii) how do
the dual-stream architecture and projection-feedback mechanism contribute to
generation quality; and (iv) how does geometric neighborhood size trade off
locality, structural coverage, and designability?

\subsection{Experimental Setup}
\label{sec:experimental_setup}

\noindent\textbf{\textit{Dataset.}}
We follow the RNA-FrameFlow preprocessing protocol~\cite{anand2025rnaframeflow}
and train on RNA-only homomeric structures from RNASolo~\cite{adamczyk2022rnasolo}
with lengths between 40 and 150 nucleotides. Each nucleotide is represented by
coupled backbone and nucleobase frames together with torsion features.

\noindent\textbf{\textit{Generation protocol.}}
We evaluate unconditional generation for lengths from 40 to 150 nucleotides
at intervals of 10. Unless otherwise specified, each method generates 20
structures per length using 100 integration steps and the same random seed.
We additionally evaluate sampling with 50--100 integration steps.

\noindent\textbf{\textit{Baselines.}}
Our primary baseline is RNA-FrameFlow~\cite{anand2025rnaframeflow}, which
generates one backbone frame per nucleotide. We also evaluate controlled
variants of \textsc{DuplexFlow} to study separate node representations, local
KNN-masked communication, projection feedback, and neighborhood size.

\noindent\textbf{\textit{Evaluation metrics.}}
We measure structural coverage using diversity and novelty, and designability
using gRNAde~\cite{joshi2025grnade} inverse folding followed by
RhoFold~\cite{shen2024rhofoldplus} structure prediction. We report two separate designability rates: scRMSD validity, defined by scRMSD $\leq 5.5$~\AA{}, and scTM validity, defined by scTM $\geq 0.45$. We assess steric validity with MolProbity
clashscore~\cite{chen2010molprobity,williams2018molprobity} and sequence
compatibility with gRNAde perplexity and token-level log-likelihood. Complete
metric definitions and reconstruction protocols are provided in
Appendix~\ref{app:evaluation_details}.

\noindent\textbf{\textit{Code availability.}}
Our implementation and documentation are publicly available at
\url{https://github.com/Braylon0603/DuplexFlow}.

\subsection{Comparison with Single-Frame RNA Generation}
\label{sec:main_results}

\noindent\textbf{\textit{Matched comparison with RNA-FrameFlow.}}
We first compare DuplexFlow with RNA-FrameFlow under a matched 100-step
protocol. Table~\ref{tab:main_results} reports structural coverage,
self-consistency designability, and backbone steric quality. Novelty is one
minus the mean nearest-reference PDBTM, so higher values are preferable.

\begin{table*}[!t]
\centering
\caption{Unconditional RNA generation at 100 integration steps. Novelty is
$1-\mathrm{PDBTM}$; validity thresholds are scRMSD $\leq5.5$~\AA{} and scTM
$\geq0.45$. Bold and underlined values denote the best and second-best
results.}
\label{tab:main_results}
\duplextablestyle{4pt}
\begin{tabular*}{\textwidth}{@{\extracolsep{\fill}}lccccc@{}}
\toprule
Model
& Diversity $\uparrow$
& Novelty ($1-\mathrm{PDBTM}$) $\uparrow$
& scRMSD valid $\uparrow$
& scTM valid $\uparrow$
& \shortstack{Backbone\\clashscore $\downarrow$} \\
\midrule
RNA-FrameFlow
& \textbf{0.475}
& \textbf{0.425}
& 0.375
& 0.358
& 29.28 \\
DuplexFlow ($K=32$)
& \underline{0.358}
& \underline{0.409}
& \underline{0.408}
& \underline{0.454}
& \underline{17.49} \\
DuplexFlow ($K=40$)
& 0.254
& 0.365
& \textbf{0.558}
& \textbf{0.533}
& \textbf{16.76} \\
\bottomrule
\end{tabular*}
\end{table*}

\noindent\textbf{\textit{Contextual comparison with prior work.}}
Table~\ref{tab:reported_generation} places DuplexFlow alongside published
inverse-folding-based evaluations of unconditional RNA generators. We keep
this comparison separate from Table~\ref{tab:main_results} because the
reported benchmark uses an scRMSD threshold of 4.3~\AA{}, rather than
5.5~\AA{}, and evaluation details may differ across studies. These results
therefore provide context rather than a strictly controlled ranking. Our
primary conclusions rely on the matched comparison in
Table~\ref{tab:main_results}.

\begin{table*}[!t]
\centering
\caption{Contextual comparison under inverse-folding evaluation. IF denotes
inverse folding followed by forward folding. Validity thresholds are scRMSD
$\leq4.3$~\AA{} and scTM $\geq0.45$; novelty is $1-\mathrm{PDBTM}$. Protocols
differ across studies, and a dash denotes an unreported value.}
\label{tab:reported_generation}
\duplextablestyle{4pt}
\begin{tabular*}{\textwidth}{@{\extracolsep{\fill}}lccccccc@{}}
\toprule
Model
& Protocol
& \shortstack{Forward-fold\\model}
& Steps
& \shortstack{scTM valid $\uparrow$\\($\geq0.45$)}
& \shortstack{scRMSD valid $\uparrow$\\($\leq4.3$~\AA{})}
& Diversity $\uparrow$
& \shortstack{Novelty $\uparrow$\\($1-\mathrm{PDBTM}$)} \\
\midrule
MMDiff (reported)~\cite{morehead2024mmdiff}
& IF & RhoFold & 100 & 0.000 & -- & -- & -- \\
RNA-FrameFlow (reported)~\cite{anand2025rnaframeflow}
& IF & RhoFold & 50 & 0.410 & -- & \textbf{0.610} & \textbf{0.460} \\
DuetRNA (reported)~\cite{li2026duetrna}
& IF & RhoFold & 100 & \underline{0.487} & \underline{0.338} & 0.268 & 0.368 \\
\midrule
RNA-FrameFlow (our evaluation)
& IF & RhoFold & 50 & 0.342 & 0.275 & \underline{0.517} & 0.416 \\
RNA-FrameFlow (our evaluation)
& IF & RhoFold & 100 & 0.358 & 0.304 & 0.475 & \underline{0.425} \\
DuplexFlow ($K=32$)
& IF & RhoFold & 100 & 0.454 & 0.325 & 0.358 & 0.409 \\
DuplexFlow ($K=40$)
& IF & RhoFold & 100 & \textbf{0.533} & \textbf{0.396} & 0.254 & 0.365 \\
\bottomrule
\end{tabular*}
\end{table*}

\noindent\textbf{\textit{Balancing designability and coverage.}}
Under the matched protocol, DuplexFlow with $K=32$ raises scTM validity from
0.358 to 0.454 and reduces mean backbone clashscore by 40.3\%. Expanding the
neighborhood to $K=40$ further improves scTM validity to 0.533, but lowers
diversity and novelty. We therefore view $K=32$ as the more balanced setting,
while $K=40$ prioritizes designability.

\begin{figure*}[!b]
    \centering
    \includegraphics[width=\textwidth]{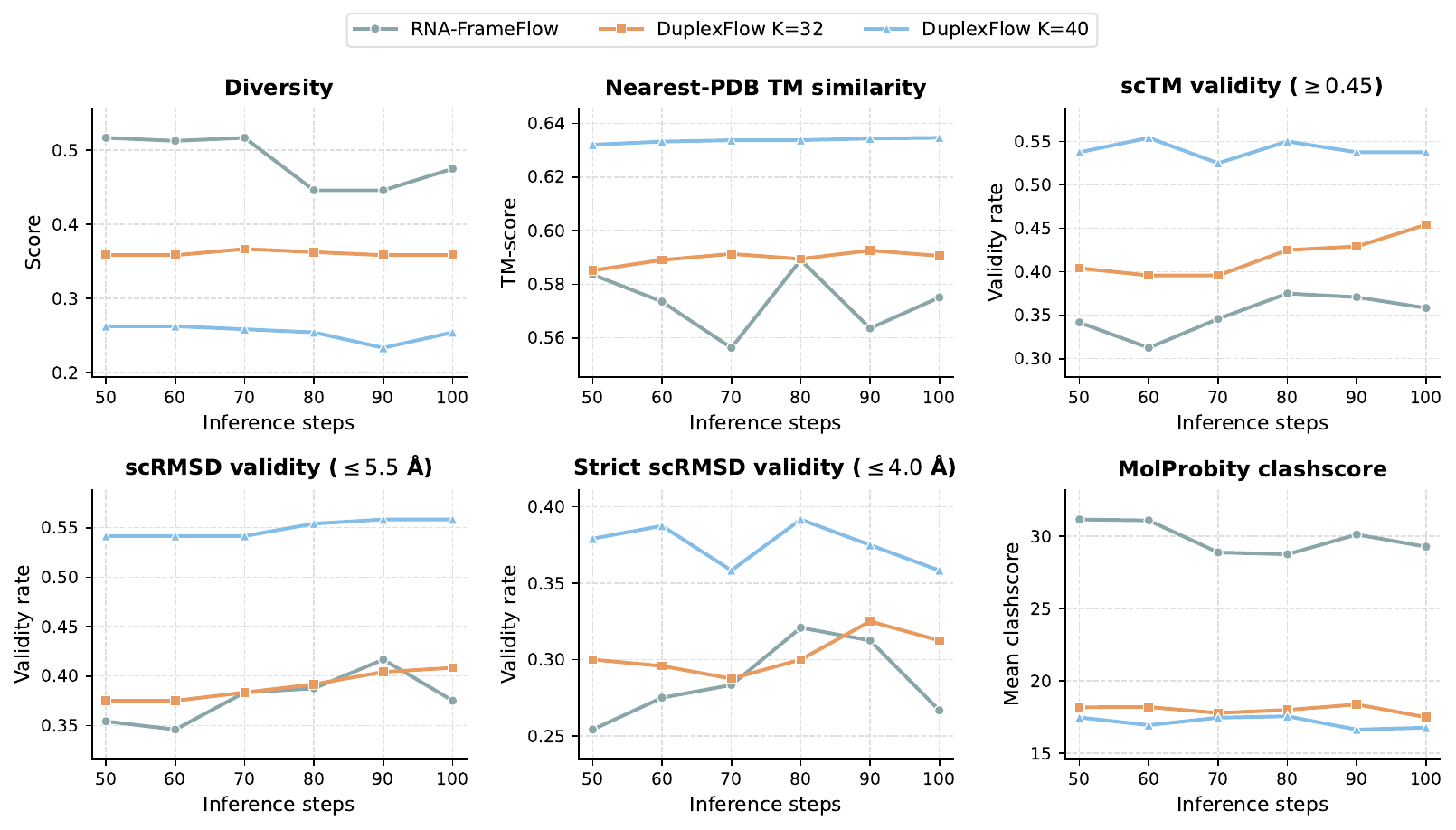}
    \caption{Generation metrics across 50--100 integration steps.}
    \Description{Line plots comparing RNA-FrameFlow and DuplexFlow with
    K equal to 32 and 40 across six inference-step settings using diversity,
    novelty, self-consistency validity, and MolProbity clashscore.}
    \label{fig:inference_steps}
\end{figure*}

\noindent\textbf{\textit{Sensitivity to the inference steps.}}
To test whether the comparison depends on a particular sampling budget,
Figure~\ref{fig:inference_steps} varies the number of inference steps from
50 to 100. Both DuplexFlow settings retain higher scTM validity and lower
clashscore than RNA-FrameFlow, and variation across step counts is smaller
than the differences among model configurations.

\begin{figure*}[!b]
    \centering
    \includegraphics[width=\textwidth]{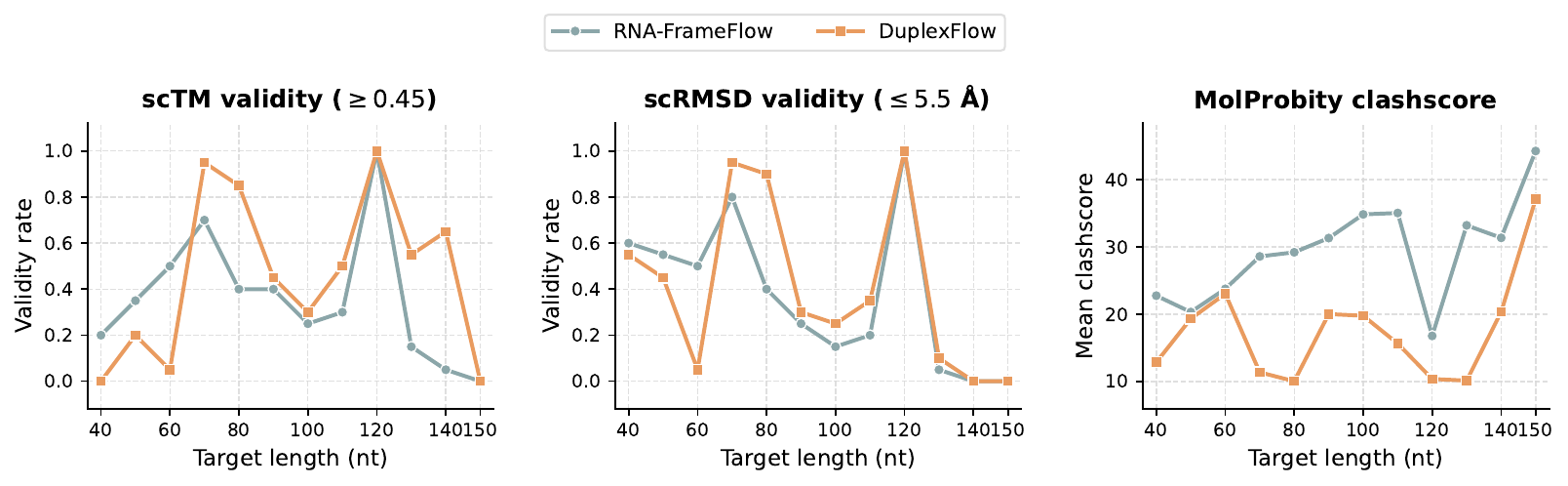}
    \caption{Generation metrics by target RNA length at 100 integration steps,
    with 20 structures per length.}
    \Description{Line plots showing self-consistency validity and mean
    MolProbity clashscore by target RNA length for RNA-FrameFlow and two
    DuplexFlow neighborhood sizes.}
    \label{fig:length_breakdown}
\end{figure*}

\noindent\textbf{\textit{Dependence on RNA length.}}
We next stratify results by chain length in Figure~\ref{fig:length_breakdown}.
RNA-FrameFlow has higher short-chain scTM validity, whereas both DuplexFlow
settings produce fewer backbone clashes across the evaluated lengths.
For medium and long RNAs, $K=40$ gives the strongest designability, suggesting
that broader geometric context is particularly useful as chain length grows. The length-wise results suggest that the aggregate performance difference is not dominated by a single RNA length regime.

\subsection{Physical Validity and Full-Atom Reconstruction}
\label{sec:physical_validity}

\noindent\textbf{\textit{Evaluation setting.}}
We assess physical validity first on a shared reconstructed backbone atom set
and then after sequence-specific nucleobases are instantiated. For the
full-atom comparison, gRNAde supplies nucleotide identities to both methods.
RNA-FrameFlow uses backbone-conditioned reconstruction, whereas DuplexFlow
uses its generated nucleobase positions and orientations; sampling and
sequence-design settings are otherwise matched. This comparison evaluates the
practical full-atom structures produced by each method's available
reconstruction pipeline, rather than isolating a shared nucleobase-placement
procedure.

\begin{table*}[!t]
\centering
\caption{Physical validity and sequence compatibility at 100 integration
steps. Values are mean (median); full-atom clashscore includes reconstructed
nucleobases.}
\label{tab:full_atom}
\duplextablestyle{4pt}
\begin{tabular*}{\textwidth}{@{\extracolsep{\fill}}lcccc@{}}
\toprule
Model & \shortstack{Backbone\\clashscore $\downarrow$} & \shortstack{Full-atom\\clashscore $\downarrow$} & \shortstack{gRNAde\\PPL $\downarrow$} & \shortstack{Log-likelihood\\per token $\uparrow$} \\
\midrule
RNA-FrameFlow + reconstruction & 29.28 (25.52) & 169.52 (164.56) & 1.627 (1.641) & $-0.478$ ($-0.495$) \\
DuplexFlow ($K=32$) & \textbf{17.49 (14.44)} & \textbf{106.99 (104.16)} & \textbf{1.551 (1.521)} & $\mathbf{-0.427}$ ($\mathbf{-0.419}$) \\
\bottomrule
\end{tabular*}
\end{table*}

\begin{figure*}[!t]
    \centering
    \includegraphics[width=\textwidth]{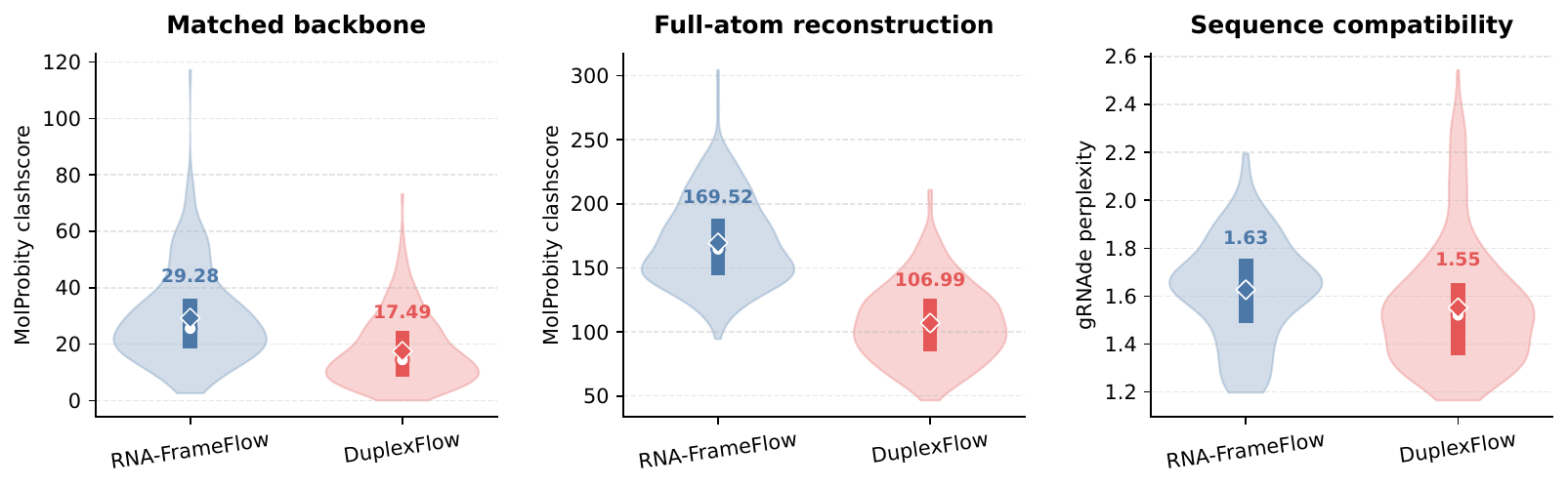}
    \caption{Distributions of physical-validity and sequence-compatibility
    metrics. Diamonds mark means, white circles mark medians, and thick bars
    show interquartile ranges.}
    \Description{Violin plots comparing backbone clashscore, full-atom
    clashscore, sequence perplexity, and token-level log-likelihood for
    RNA-FrameFlow and DuplexFlow.}
    \label{fig:physical_validity}
\end{figure*}

\noindent\textbf{\textit{Steric quality after reconstruction.}}
On the shared backbone atoms, DuplexFlow reduces the mean and median
clashscores by 40.3\% and 43.4\%, respectively. Under the respective full-atom
reconstruction pipelines, the mean clashscore is also 36.9\% lower. The
distributional view in Figure~\ref{fig:physical_validity} indicates that this
difference is not limited to a few samples.

\noindent\textbf{\textit{Sequence compatibility.}}
DuplexFlow lowers gRNAde perplexity by 4.6\% and mean negative log-likelihood
by 10.7\%. These results are consistent with a benefit from generated
nucleobase geometry. Moreover, the remaining full-atom clashes show that atomic
refinement is still needed.

\noindent\textbf{\textit{Direct nucleobase geometry.}}
To examine the geometry hidden by backbone-level metrics, we evaluate
attachment, FR3D-annotated pairing and stacking~\cite{sarver2008fr3d}, and
sugar conformation in 240 structures per method. RNAfitme~\cite{antczak2018rnafitme}
provides a reconstruction control on the same DuplexFlow backbones and
designed sequences: its nucleoside mode fixes selected sugar--phosphate
atoms but rebuilds the remaining sugar and nucleobase atoms.
We also measure 157 experimental RNASolo RNAs from sequence and structural
clusters absent from training. These references span 151--300 nt rather than
40--150 nt, so their geometry is descriptive, not a length-matched benchmark.

\begin{table*}[!t]
\centering
\caption{Nucleobase geometry after sequence-specific reconstruction.
Bold marks the closest value to the experimental reference for each scalar
component. RNA-FF denotes
RNA-FrameFlow; Exp. denotes the experimental reference.}
\label{tab:nucleobase_geometry}
\duplextablestyle{4pt}
\begin{tabular*}{\textwidth}{@{\extracolsep{\fill}}lcccc@{}}
\toprule
Metric & RNA-FF & DuplexFlow & RNAfitme & Exp. \\
\midrule
C1$'$--N length (\AA{}) & \textbf{1.472} & 1.550 & 1.484 & 1.475 \\
O4$'$--C1$'$--N angle ($^\circ$) & \textbf{108.0} & 110.0 & 112.0 & 108.9 \\
\addlinespace[2pt]
cWW $d/\theta$ & 6.51/14.5 & 6.27/\textbf{11.8} & \textbf{6.37}/18.7 & 6.36/12.9 \\
\addlinespace[2pt]
Adjacent /nt & 0.847 & 0.792 & \textbf{0.769} & 0.731 \\
Adjacent $d/\theta$ & 4.17/12.0 & \textbf{4.21/10.1} & 4.27/14.8 & 4.22/10.3 \\
Adjacent $h/\ell$ (\AA{}) & 3.67/1.86 & \textbf{3.60}/2.12 & 3.63/\textbf{2.13} & 3.46/2.30 \\
\addlinespace[2pt]
Nonlocal /nt & 0.295 & \textbf{0.308} & 0.264 & 0.359 \\
Nonlocal $d/\theta$ & 5.43/11.4 & \textbf{5.25}/8.9 & 5.27/\textbf{12.9} & 5.15/13.6 \\
Nonlocal $h/\ell$ (\AA{}) & 3.02/4.41 & \textbf{3.34/3.98} & 3.26/4.00 & 3.35/3.89 \\
\addlinespace[2pt]
C3$'$-endo (\%) & 91.9 & 87.8 & \textbf{75.4} & 80.6 \\
C2$'$-endo (\%) & 5.7 & \textbf{11.4} & 5.0 & 11.9 \\
\bottomrule
\end{tabular*}
\end{table*}

Here, N is the glycosidic nitrogen (N9 for purines, N1 for pyrimidines).
For annotated contacts, $d/\theta$ gives the base-centroid distance
(\AA{}) and acute base-normal angle (degrees), and $h/\ell$ gives vertical
and lateral offsets. Adjacent and nonlocal stacking have sequence separation
1 and $>1$, respectively; /nt denotes contacts per nucleotide.
Contact geometry is the median of per-structure medians among contact-positive
structures; other entries are means across structures.

\noindent\textbf{\textit{Reference-like interactions and remaining limitations.}}
In Table~\ref{tab:nucleobase_geometry}, DuplexFlow is closest to the reference
on 9 of 16 scalar components, including cWW orientation, adjacent stacking
distance and orientation, nonlocal stacking offsets, and the C2$'$-endo
fraction. These results support plausible generated nucleobase interaction
geometry, not native-pose accuracy. RNA-FrameFlow better matches attachment
geometry, partly reflecting its template-constrained reconstruction rather
than learned nucleobase placement. RNAfitme is also closer on some components
and rebuilds sugars as well as bases. DuplexFlow's attachment length still
needs refinement, and cWW density remains below the reference
(0.073 versus 0.268 pairs/nt).

\subsection{Projection Feedback Improves Geometric Refinement}
\label{sec:feedback_results}

To determine whether projection is useful as learned feedback rather than
only as deterministic cleanup, Table~\ref{tab:feedback_ablation} compares no
projection, postprocessing-only projection, and projection feedback. All
variants use $K=32$ and the same evaluation protocol.

\begin{table}[!t]
\centering
\caption{Comparison of projection feedback with no projection and
postprocessing-only correction.}
\label{tab:feedback_ablation}
\duplextablestyle{3pt}
\begin{tabular*}{\columnwidth}{@{\extracolsep{\fill}}lcccc@{}}
\toprule
Variant & \shortstack{scTM\\valid $\uparrow$} & \shortstack{scRMSD\\valid $\uparrow$} & \shortstack{Clash\\mean $\downarrow$} & \shortstack{Clash\\median $\downarrow$} \\
\midrule
No projection feedback & 0.375 & 0.342 & 25.68 & 21.78 \\
Postprocess only & 0.329 & 0.333 & 23.77 & 19.86 \\
Projection feedback & \textbf{0.458} & \textbf{0.408} & \textbf{17.49} & \textbf{14.44} \\
\bottomrule
\end{tabular*}
\end{table}

\noindent\textbf{\textit{Feedback beyond postprocessing.}}
Postprocessing alone modestly lowers clashscore but does not improve
designability. When the same correction is encoded for learned refinement,
scTM validity rises from 0.375 to 0.458 and mean clashscore falls by 31.9\%.
The joint improvement supports exposing geometric errors to the model rather
than correcting only the final coordinates. The postprocessing-only variant separates the deterministic effect of the projector from the effect of making the correction visible to the network.

\begin{figure}[!t]
    \centering
    \includegraphics[width=\columnwidth]{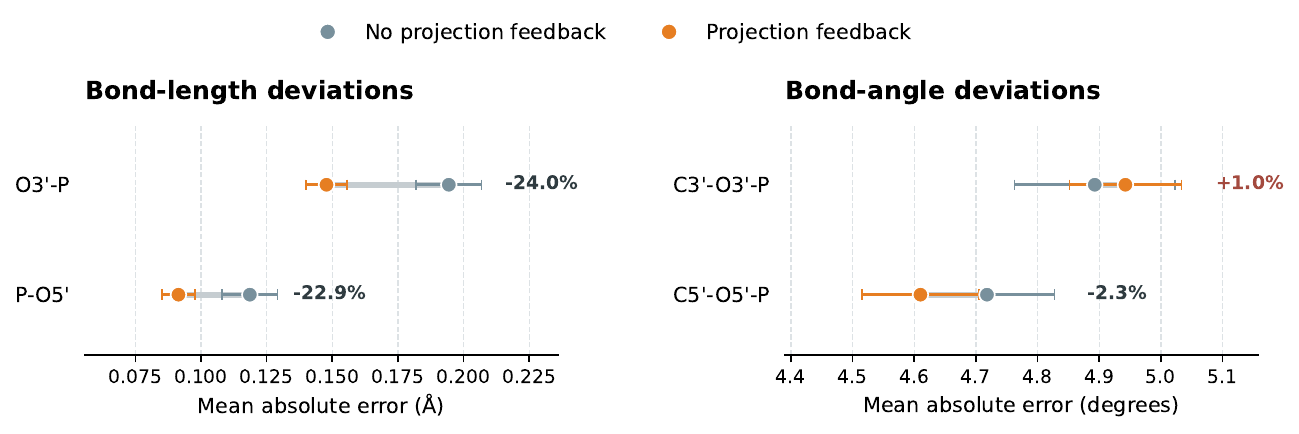}
    \caption{Local geometric deviations with and without projection feedback.
    Dumbbells connect means, whiskers show 95\% confidence intervals, and
    near-zero template-constrained quantities are omitted.}
    \Description{Dumbbell plots with confidence intervals comparing
    phosphodiester bond-length and bond-angle deviations with and without
    projection feedback.}
    \label{fig:projection_feedback_geometry}
\end{figure}

\noindent\textbf{\textit{Local effect of geometric feedback.}}
Figure~\ref{fig:projection_feedback_geometry} further localizes this effect at
the bond and angle level. Projection feedback mainly reduces phosphodiester
linkage-distance errors and suppresses large angular violations.

\subsection{Controlled Architectural Ablations}
\label{sec:ablation}

We examine frame parameterization, separate latent states, feedback content,
and the amount of geometric context available to each node.

\noindent\textbf{\textit{Matched frame and feedback controls.}}
Table~\ref{tab:controlled_frame_feedback} extends the shared-state comparison
with absolute-frame and raw-geometry controls, using fixed epoch-159
checkpoints. The absolute-frame variant changes nucleobase parameterization
and its corresponding corruption, updates, and supervision while retaining
the architecture, projection feedback, data, and training budget.
The raw-geometry variant retains the same number of trunk evaluations and
feedback capacity but supplies unprojected provisional geometry instead of
projection corrections.

\begin{table*}[!t]
\centering
\caption{Controlled frame, latent-state, and feedback ablations.
All variants use $K=32$, 100 sampling steps, and the same 343 novelty
references. Metrics follow Table~\ref{tab:main_results}; clashscore is the
mean on shared backbone atoms. Percentage-point changes use unrounded rates.}
\label{tab:controlled_frame_feedback}
\label{tab:dual_node_ablation}
\duplextablestyle{4pt}
\begin{tabular*}{\textwidth}{@{\extracolsep{\fill}}lccccc@{}}
\toprule
Model
& Diversity $\uparrow$
& Novelty $\uparrow$
& scRMSD valid $\uparrow$
& scTM valid $\uparrow$
& Clashscore $\downarrow$ \\
\midrule
Absolute frames + projection & \textbf{0.588} & \textbf{0.436} & 0.313 & 0.317 & 25.76 \\
Shared residue state + projection & 0.246 & 0.392 & 0.354 & 0.358 & \textbf{15.60} \\
Relative frames + raw geometry & 0.375 & 0.411 & 0.400 & 0.413 & 19.37 \\
DuplexFlow & 0.358 & 0.409 & \textbf{0.408} & \textbf{0.458} & 17.49 \\
\bottomrule
\end{tabular*}
\end{table*}

\noindent\textbf{\textit{Relative frames and projection information.}}
Relative frames improve scTM validity over the absolute-frame control by
14.2 percentage points and reduce mean clashscore by 32.1\%, with lower
diversity and novelty. Against the raw-geometry control, projection feedback
improves scTM validity by 4.6 percentage points and lowers clashscore by
9.7\%, with modest scRMSD changes and slightly lower coverage. Thus, projection
information adds a benefit beyond additional trunk calls, although the
projection operator itself adds computational overhead.

\noindent\textbf{\textit{Role of separate latent states.}}
Both variants retain dual frames. Separate states raise scTM validity from
0.358 to 0.458, diversity from 0.246 to 0.358, and novelty from 0.392 to 0.409.
The shared-state variant has lower clashscore, so the benefit is improved
designability and coverage rather than uniformly better steric quality.

\noindent\textbf{\textit{Neighborhood comparison.}}
Holding the remaining architecture fixed, Table~\ref{tab:k_sweep} compares
fully connected communication with KNN-masked neighborhoods for
$K\in\{16,24,32,40\}$.

\begin{table*}[!t]
\centering
\caption{Fully connected and KNN-masked communication across neighborhood
sizes.}
\label{tab:k_sweep}
\duplextablestyle{4pt}
\begin{tabular*}{\textwidth}{@{\extracolsep{\fill}}lcccccc@{}}
\toprule
Model variant
& Diversity $\uparrow$
& Novelty ($1-\mathrm{PDBTM}$) $\uparrow$
& scRMSD valid $\uparrow$
& scTM valid $\uparrow$
& Clash mean $\downarrow$
& Clash median $\downarrow$ \\
\midrule
Fully connected
& 0.417 & 0.387 & 0.363 & 0.371 & 16.80 & 13.09 \\
KNN, $K=16$
& 0.375 & 0.422 & 0.379 & 0.379 & 18.15 & 14.14 \\
KNN, $K=24$
& \textbf{0.567}
& \textbf{0.460}
& 0.300
& 0.267
& \textbf{16.17}
& \textbf{12.61} \\
KNN, $K=32$
& 0.358 & 0.409 & 0.408 & 0.458 & 17.49 & 14.44 \\
KNN, $K=40$
& 0.254
& 0.365
& \textbf{0.558}
& \textbf{0.533}
& 16.76
& 12.81 \\
\bottomrule
\end{tabular*}
\end{table*}

\noindent\textbf{\textit{Effect of neighborhood size.}}
The sweep reveals a quality--coverage trade-off: $K=40$ gives the strongest
designability, whereas $K=24$ gives the highest diversity. We use $K=32$ as
the default because it improves scTM validity over fully connected
communication while retaining moderate diversity and comparable steric
quality.

\subsection{Qualitative Analysis and Case Studies}
\label{sec:qualitative}

We complement aggregate metrics with representative structures spanning the
evaluated length range.

\noindent\textbf{\textit{Selection protocol.}}
Short-, medium-, and long-chain examples are chosen by a fixed ranking based
on scTM, scRMSD, and clashscore rather than by visual inspection.

\begin{figure}[!t]
    \centering
    \includegraphics[width=\columnwidth]
    {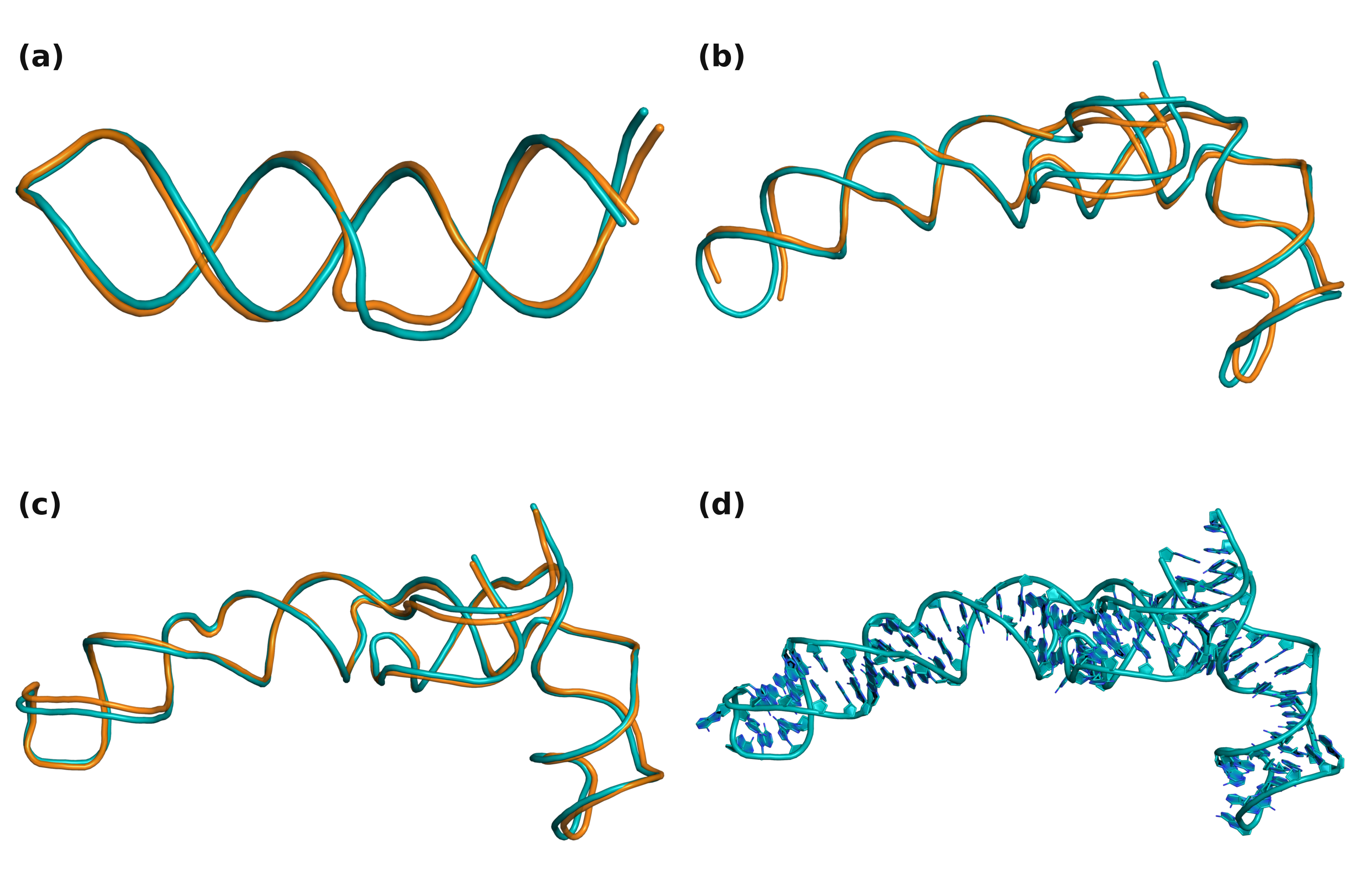}
    \caption{Selected examples at (a) 50, (b) 110, and (c) 120 nt. Teal shows
    generated backbones and orange shows refolded structures; (d) is the
    full-atom reconstruction of (c).}
    \Description{Three overlays of generated and inverse-designed refolded
    RNA backbones at 50, 110, and 120 nucleotides, followed by a full-atom
    rendering of the 120-nucleotide example.}
    \label{fig:qualitative_cases}
\end{figure}

\noindent\textbf{\textit{Agreement across RNA lengths.}}
The generated and refolded backbones preserve similar global organization in
all three examples, and panel (d) illustrates full-atom reconstruction from
the generated nucleobase poses. These cases complement, but do not establish,
native nucleobase-pose, pairing, or stacking accuracy. A representative
failure case is provided in Appendix~\ref{app:qualitative_failure}.

\section{Limitations and Ethical Considerations}

\noindent\textbf{\textit{Limitations.}}
DuplexFlow represents each nucleotide using rigid backbone and base frames rather than directly generating all atoms. Consequently, full-atom quality still depends on sequence-conditioned reconstruction, and the remaining clashscores indicate that further atomic refinement is needed. In addition, the fixed operator corrects only selected bond lengths and angles around the linkage between adjacent nucleotides; it does not model solvent, ions, base-pairing energies, or other long-range interactions. Our experiments are limited to computational evaluation of RNA chains between 40 and 150 nucleotides; broader structural classes and experimental validation remain necessary.

\noindent\textbf{\textit{Ethical Considerations.}}
We use publicly available structural data and no personal or human-subject information. Although RNA generation may support therapeutic and biological research, it also has potential dual-use risks. We therefore recommend that downstream synthesis and experimental testing follow institutional biosafety review and applicable regulations.

\section{Conclusion}

We introduced \textsc{DuplexFlow}, a flow-matching model that jointly generates
coupled RNA backbone and nucleobase frames. This representation moves beyond
backbone-only generation by making nucleobase placement part of the generative
state rather than a downstream reconstruction detail. In the balanced $K=32$
configuration, DuplexFlow improves backbone designability and steric quality
while retaining moderate structural coverage. More broadly, the results suggest
that explicit backbone--nucleobase coupling is a useful step toward physically
aware RNA structure generation. Future work will extend the framework toward
direct all-atom generation, richer physical constraints, and conditional
sequence-structure design.

\section{Generative AI Usage}

Generative AI tools were used to support code development, code refactoring, and language editing during manuscript preparation. All AI-assisted text and code were reviewed by the authors. The authors are responsible for the scientific content of the paper, including the study design, experiments, analyses, and reported results.


\begin{acks}
We thank the anonymous reviewers for their constructive feedback, which
helped improve this paper. This work was supported in part by the National
Science Foundation (NSF) under Grants CNS-2431516 and IIS-2551751, and by
the National Institutes of Health (NIH) under Grant 1OT2OD038051-01.
\end{acks}

\bibliographystyle{ACM-Reference-Format}
\nocite{wen2026galsfold,du2025retrievalenzyme,shu2025proteinalignment,jin2024prollm,juan2024moleculardataprogramming,wang2024graphsam,liu2023dspar,liu2023rsc,duan2022largescale}
\bibliography{references}

\appendix

\section{Additional Related Work}
\label{app:additional_related_work}

RNAComposer and trRosettaRNA illustrate template-based assembly and
learning-based RNA prediction~\cite{popenda2012rnacomposer,wang2023trrosettarna};
broader biomolecular predictors include AlphaFold~3 and
RoseTTAFold All-Atom~\cite{abramson2024alphafold3,krishna2024rfaa}.
Geometric foundations include equivariant graph
representations~\cite{bronstein2017geometric,schutt2021painn}, continuous
neural dynamics~\cite{chen2018neuralode}, and protein generation with
Genie and Chroma~\cite{lin2023genie,ingraham2023chroma}.
ProteinMPNN provides a complementary example of structure-conditioned
sequence design~\cite{dauparas2022proteinmpnn}, while RNA sugar-pucker
analysis motivates evaluating more than global
fold similarity~\cite{clay2017sugarPuckers}.

\section{Implementation and Hyperparameters}
\label{app:implementation}

\noindent\textbf{\textit{Architecture and optimization.}}
Table~\ref{tab:hyperparameters_appendix} specifies the default $K=32$
configuration. Backbone and nucleobase states use separate parameters.
Each edge MLP has three 128-dimensional layers, ReLU after the first two,
and output layer normalization.

\begin{table}[!ht]
\centering
\caption{Default architecture and training configuration.}
\label{tab:hyperparameters_appendix}
\duplextablestyle{3pt}
\begin{tabular*}{\columnwidth}{@{\extracolsep{\fill}}lc@{}}
\toprule
Setting & Value \\
\midrule
Node / edge dimension & 256 / 128 \\
Endpoint / relative-index dimension & 64 / 64 \\
Denoising blocks & 6 \\
Backbone IPA heads / hidden dimension & 8 / 128 \\
IPA query-key / value points & 8 / 12 \\
Transformer layers / heads per stream & 2 / 4 \\
Cross-stream heads / query-key / value & 4 / 64 / 64 \\
Neighbors / retained sequence window & $32$ / $|i-j|\leq4$ \\
Distance bins / range (\AA{}) & $22$ / $[10^{-3},20]$ \\
Optimizer / learning rate & AdamW / $10^{-4}$ \\
Maximum batch size / gradient clipping & 28 / 1.0 \\
Training epochs & 200 \\
\bottomrule
\end{tabular*}
\end{table}

\noindent\textbf{\textit{Time scaling and losses.}}
Training samples $t\in[0.01,0.99]$. The gate
$g(t)=\operatorname{clip}(t,0,1)$ scales nucleobase within-stream messages,
incoming cross-stream messages, and relative-frame increments, but not
backbone updates. Feedback uses $\lambda(t)=t$; projection and feedback
strengths are both 1.0.
Backbone translation/rotation loss weights are 2/1; relative-frame,
auxiliary, torsion, and base/backbone--base pair-distance losses have unit
weights. Coordinate auxiliaries apply only at $t>0.25$, with decoded
backbone coordinates and all-pair distances scaled by 0.1. Sequence,
explicit steric-repulsion, and projection-residual losses are not used.

\noindent\textbf{\textit{Controlled variants.}}
The absolute-frame control changes nucleobase parameterization and its
associated corruption, updates, and supervision. The shared-state control
retains both frames but ties their node representations. The raw-geometry
control retains the trunk-call count and feedback capacity but replaces
projection corrections with provisional geometry. Other settings remain
matched, except for the explicitly varied component.

\section{Pair Features and Neighborhoods}
\label{app:pair_features}

Let $b_i,a_i$ be the backbone and absolute-base origins, $n_i$ the third
absolute-base rotation axis, and $u(x,y)=(y-x)/\|y-x\|_2$.
Here $D(x,y)$ denotes a 22-bin distance encoding over
$[10^{-3},20]$~\AA{}, and $b_i^{\mathrm{sc}}$ is the self-conditioned
backbone origin. The geometric edge features are
\begin{equation}
\begin{aligned}
g_{ij}^{\mathrm{bone}}={}&[
 D(b_i,b_j),D(b_i^{\mathrm{sc}},b_j^{\mathrm{sc}}),D(b_i,a_j),\\
 &n_j^\top u(a_j,b_i)],\\
g_{ij}^{\mathrm{base}}={}&[
 D(a_i,a_j),D(a_i,b_j),n_i^\top n_j,\\
 &n_i^\top u(a_i,a_j),n_j^\top u(a_j,a_i),
 n_i^\top u(a_i,b_j)],\\
g_{ij}^{\mathrm{cross}}={}&[
 D(b_i,a_j),D(a_i,b_j),\\
 &n_j^\top u(a_j,b_i),n_i^\top u(a_i,b_j)].
\end{aligned}
\label{eq:complete_pair_geometry}
\end{equation}
Each vector is concatenated with 64-dimensional projections of both
endpoint states and a 64-dimensional encoding of $i-j$, giving raw
dimensions $192+(3\times22+1)=259$,
$192+(2\times22+4)=240$, and
$192+(2\times22+2)=238$, respectively. Within-stream edges use states
from the same stream; cross-stream edges use backbone and base states.
Base self-conditioning adds
a learned projection of the pairwise six-dimensional $\mathrm{SE}(3)$
log map. Each receiver independently selects $K$ nearest sources of each
frame type, retaining sequence-local and self edges. The cross-stream
tensor uses the union of both directed masks. Masks from the noisy frame
origins are reused for the provisional and feedback-guided predictions;
pair tensors remain dense.

\section{Local Projection and Feedback}
\label{app:projection_details}

\noindent\textbf{\textit{Correction operator.}}
For adjacent nucleotides $(i-1,i)$, the operator regularizes
$\mathrm{C4}'_i$--$\mathrm{C5}'_i$--$\mathrm{O5}'_i$ while preserving its
azimuthal direction. Two candidate phosphate positions, constructed from
$\mathrm{O3}'_{i-1}$ and $\mathrm{O5}'_i$, are averaged with coefficient
0.5. The $\mathrm{OP1/OP2}$ offsets are transported between the raw and
corrected phosphate frames and rescaled.
Table~\ref{tab:projection_targets_appendix} lists the reference geometry.
This local regularizer does not enforce pairing, stacking, solvent, ions,
or tertiary contacts.

\begin{table}[!ht]
\centering
\caption{Reference bond lengths and angles for local correction.}
\label{tab:projection_targets_appendix}
\duplextablestyle{3pt}
\begin{tabular*}{\columnwidth}{@{\extracolsep{\fill}}lc@{}}
\toprule
Quantity & Target \\
\midrule
$d(\mathrm{C5}',\mathrm{O5}')$ & 1.424~\AA{} \\
$d(\mathrm{O3}'_{i-1},\mathrm{P}_i)$ & 1.606~\AA{} \\
$d(\mathrm{P},\mathrm{O5}')$ & 1.593~\AA{} \\
$d(\mathrm{P},\mathrm{OP1/OP2})$ & 1.485~\AA{} \\
$\angle(\mathrm{C4}',\mathrm{C5}',\mathrm{O5}')$ & $111.5^\circ$ \\
$\angle(\mathrm{C3}',\mathrm{O3}',\mathrm{P})$ & $120.04^\circ$ \\
$\angle(\mathrm{C5}',\mathrm{O5}',\mathrm{P})$ & $120.80^\circ$ \\
\bottomrule
\end{tabular*}
\end{table}

\noindent\textbf{\textit{Feedback encoding.}}
Let $Q_i$ collect the coordinates of $\mathrm{O5}'_i$, $\mathrm{P}_i$,
$\mathrm{OP1}_i$, and $\mathrm{OP2}_i$. Their projection displacements are
$\Delta Q_i=Q_i^{\mathrm{proj}}-Q_i^{\mathrm{raw}}$.
Using backbone rotations $R_i$ and vectorization
$\operatorname{vec}$, the two directed feedback features are
\begin{equation}
\begin{aligned}
u_{i-1,i}^{\mathrm{fb}}
 &=[\operatorname{vec}(R_i^\top\Delta Q_i),
    \|\Delta Q_i\|_{2,\mathrm{atom}},\Delta\ell_i,+1],\\
u_{i,i-1}^{\mathrm{fb}}
 &=[\operatorname{vec}(R_{i-1}^\top\Delta Q_i),
    \|\Delta Q_i\|_{2,\mathrm{atom}},\Delta\ell_i,-1].
\end{aligned}
\label{eq:feedback_feature_details}
\end{equation}
The terms contain 12 displacement components, four displacement norms,
five bond-length changes $\Delta\ell_i$ (the four bond types in
Table~\ref{tab:projection_targets_appendix},
counting $\mathrm{P}$--$\mathrm{OP1}$ and
$\mathrm{P}$--$\mathrm{OP2}$ separately), and one direction sign,
totaling 22 values. Nonadjacent edges receive zero feedback.
The provisional prediction and projection are detached. Three learned
adapters augment the edge types; the final prediction restarts from the
original noisy node/frame states, with shared network parameters.
Only the final prediction propagates gradients.

Local-frame displacement components encode direction; their norms encode
magnitude. Bond-length changes identify violated constraints, and the sign
distinguishes sequence direction. Projected coordinates supply feedback
features only and never replace the generated structure.

\section{Evaluation and Reconstruction Protocol}
\label{app:evaluation_details}

Unless specified otherwise, each method generates 20 structures at each
length $40,50,\ldots,150$, with 100 integration steps and seed 123.
Diversity is the qTMclust cluster count at threshold 0.45 divided by the
sample count. Each structure's PDBTM is its maximum US-align TM-score
against the reference set; novelty is $1-\operatorname{mean}(\mathrm{PDBTM})$.
gRNAde designs a sequence and RhoFold predicts its fold; validity rates use
scRMSD $\leq5.5$~\AA{} and scTM $\geq0.45$ separately.
MolProbity counts severe overlaps per 1,000 atoms. Backbone evaluation uses
identical atom sets; full-atom evaluation uses sequence-specific
reconstruction with generated base poses for DuplexFlow and single-frame
reconstruction for RNA-FrameFlow. We report means and medians.
Sequence perplexity is the exponential of the negative mean gRNAde
log-likelihood per nucleotide. These compatibility measures do not establish
experimental folding or function.

\noindent\textbf{\textit{Direct nucleobase geometry.}}
FR3D contact geometry uses medians of per-structure medians over
contact-positive structures; attachment and pucker metrics use means.
Adjacent stacks have sequence separation one; nonlocal stacks have larger
separations. RNAfitme rebuilds sugars and bases on the same backbones and
sequences while fixing selected sugar--phosphate atoms, so it is not a
base-only control. The 157 experimental references exclude training clusters
but span 151--300 nt. Their comparison is descriptive, not length-matched,
and assesses plausibility rather than native-pose accuracy.

\section{Additional Qualitative Analysis}
\label{app:qualitative_failure}

\begin{figure}[!htb]
    \centering
    \includegraphics[width=\columnwidth]{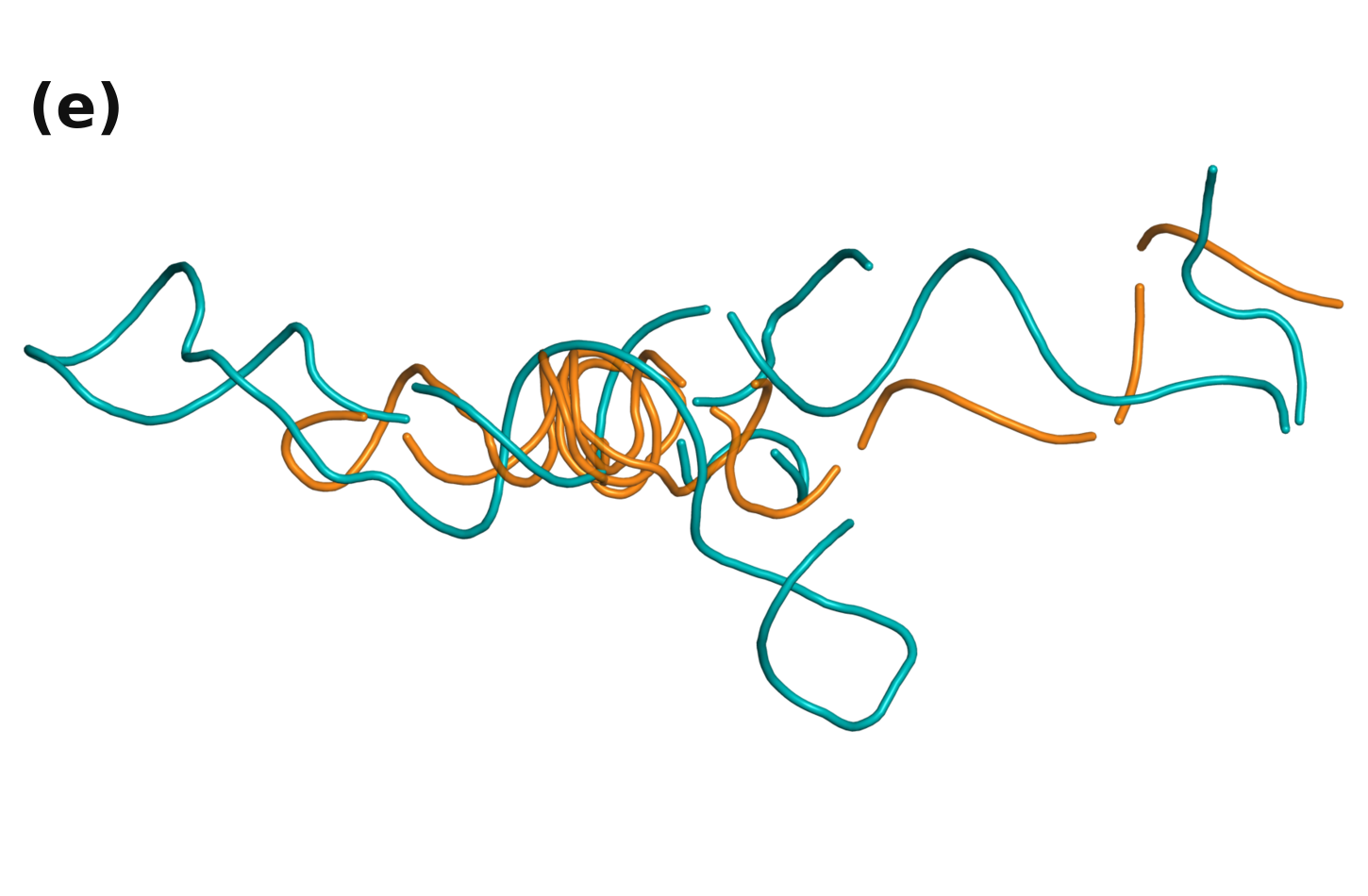}
    \caption{A 110-nt failure case: generated backbone (teal) and
    refolded structure (orange).}
    \label{fig:qualitative_failure}
    \Description{Generated and refolded RNA backbones with different
    global topologies.}
\end{figure}

Figure~\ref{fig:qualitative_failure} shows global-topology disagreement
after inverse folding (scTM 0.134; scRMSD 23.06~\AA{}), illustrating remaining
long-range modeling and refinement needs.

\end{document}